\PassOptionsToPackage{unicode}{hyperref}
\PassOptionsToPackage{hyphens}{url}
\documentclass[
  10pt,
]{article}
\usepackage{xcolor}
\usepackage{amsmath,amssymb}
\usepackage{iftex}
\ifPDFTeX
  \usepackage[T1]{fontenc}
  \usepackage[utf8]{inputenc}
  \usepackage{textcomp} 
\else 
  \usepackage{unicode-math} 
  \defaultfontfeatures{Scale=MatchLowercase}
  \defaultfontfeatures[\rmfamily]{Ligatures=TeX,Scale=1}
\fi
\usepackage{lmodern}
\ifPDFTeX\else
\fi
\IfFileExists{upquote.sty}{\usepackage{upquote}}{}
\IfFileExists{microtype.sty}{
  \usepackage[]{microtype}
  \UseMicrotypeSet[protrusion]{basicmath} 
}{}
\makeatletter
\@ifundefined{KOMAClassName}{
  \IfFileExists{parskip.sty}{%
    \usepackage{parskip}
  }{
    \setlength{\parindent}{0pt}
    \setlength{\parskip}{6pt plus 2pt minus 1pt}}
}{
  \KOMAoptions{parskip=half}}
\makeatother
\usepackage{longtable,booktabs,array}
\usepackage{calc} 
\usepackage{etoolbox}
\makeatletter
\patchcmd\longtable{\par}{\if@noskipsec\mbox{}\fi\par}{}{}
\makeatother
\IfFileExists{footnotehyper.sty}{\usepackage{footnotehyper}}{\usepackage{footnote}}
\makesavenoteenv{longtable}
\usepackage{graphicx}
\makeatletter
\newsavebox\pandoc@box
\newcommand*\pandocbounded[1]{
  \sbox\pandoc@box{#1}%
  \Gscale@div\@tempa{\textheight}{\dimexpr\ht\pandoc@box+\dp\pandoc@box\relax}%
  \Gscale@div\@tempb{\linewidth}{\wd\pandoc@box}%
  \ifdim\@tempb\p@<\@tempa\p@\let\@tempa\@tempb\fi
  \ifdim\@tempa\p@<\p@\scalebox{\@tempa}{\usebox\pandoc@box}%
  \else\usebox{\pandoc@box}%
  \fi%
}
\def\fps@figure{htbp}
\makeatother
\providecommand{\tightlist}{%
  \setlength{\itemsep}{0pt}\setlength{\parskip}{0pt}}

\usepackage[margin=1in]{geometry}
\usepackage{microtype}
\usepackage{booktabs,longtable,array,calc}
\usepackage{graphicx}
\usepackage{xurl}
\usepackage[hidelinks]{hyperref}
\providecommand{\tightlist}{\setlength{\itemsep}{0pt}\setlength{\parskip}{0pt}}
\usepackage{bookmark}
\IfFileExists{xurl.sty}{\usepackage{xurl}}{} 
\hypersetup{
  pdftitle={How much room for a product? A slot census of English microdramas},
  hidelinks,
  pdfcreator={LaTeX via pandoc}}

\title{How much room for a product? A slot census of English
microdramas}
\author{Ashu Pandey \\ Autoclause Inc.}
\date{}

\begin{document}
\maketitle
\begin{abstract}
Microdramas are vertical short-drama series that cut about every 2
seconds. A product can be added to such a series after filming only if
some shots keep a free, steady, visible place for it. We measure how
many shots do. We collect 105 English-audio videos (42.9 hours) from the
official YouTube channels of 10 microdrama apps, detect 67,277 shots,
and sample 2,996 of them. A cheap vision model (gemini-3.1-flash-lite)
reports 4.6 placeable seconds per minute with the subtitle band
excluded, and 10.9 with the band ignored. We then label 296 shots by
hand. The hand-labelled estimate is 2.0 placeable seconds per minute
(95\% interval 0.6 to 3.7). It rests on 9 shots with a usable slot. A
second, independent rater gives the same value (1.9, interval 0.7 to
3.7), and the two people agree well on which shots hold a usable slot
(kappa 0.70). On the same shots the model says 3.7 and 9.7. The model
finds most of the slots people find, but it adds many hands and seats
that people do not count, and its boxes rarely match theirs. A standard
prevalence correction fails because it has too few positives. We
conclude that model labels are not ground truth for this task. In an
insertion test, a person confirmed 51 of 104 slots the model called
usable. A consumer image-editing tool then placed a generic product
cleanly in 30 of 50, on one try each (60\%, interval 46 to 72\%). Scale
was the most common failure.
\end{abstract}

\section{Introduction}\label{introduction}

A microdrama is a series of very short episodes, filmed for vertical
phone screens. Episodes are often posted in long compilations. The pace
is fast. In our corpus the footage cuts 26.2 times per minute, and the
median shot lasts 1.88 seconds.

Advertisers and platforms have started to ask whether a product can be
added to such footage after it is filmed. Generative editing tools now
make this look possible. A product image is edited into a frame, and a
short clip is made from the edited frame. Whether this is worth doing
depends on a number that nobody has published: how much of the footage
has a place where a product could sit without harming the story.

The number matters because the footage is hostile to placement. Shots
are short, and a place must stay in view for the whole shot. Close-ups
of faces dominate, and a face is never a slot. Subtitles are burned into
the frame and cover part of the picture. Cameras often move. A place
that fails any of these tests is of no use. So the room may be small,
and the answer decides whether post-production placement is a business
at all.

We measure it. We call the result a slot census. We count, in each shot,
the places where a hand-sized to tabletop-sized product could sit or be
held. We then apply a fixed rule for when such a place is usable. The
headline unit is placeable seconds per minute. A second counts when its
shot holds at least one usable slot.

We also ask whether a cheap vision model can do the counting. A model is
attractive because the corpus is large. A person cannot label 67,277
shots. We run two tiers of Google Gemini models on 2,996 shots, and then
compare against a hand-labelled gold set of 296 shots.

The headline carries a caveat, and we state it here. The estimate rests
on 9 shots with a usable slot, so the interval is wide. The gold set was
labelled by the author. A second, independent person labelled 100 of its
shots and reached the same value (Section 5.5).

Our contributions are these.

\begin{itemize}
\tightlist
\item
  \textbf{A measurement.} We report 2.0 placeable seconds per minute
  (95\% interval 0.6 to 3.7) for English microdramas on the official
  channels of 10 apps, from hand labels on 296 shots.
\item
  \textbf{A comparison with a cheap model.} A cheap vision model gives
  about twice that value with the subtitle band excluded, and more than
  four times with the band ignored. Most of its extra slots are hands
  and seats.
\item
  \textbf{A negative result on correction.} The standard prevalence
  correction does not rescue the model census, because the gold set
  holds too few positives.
\item
  \textbf{A second rater.} An independent person labelled 100 of the
  gold shots and reached the same value, with good agreement on usable
  slots.
\item
  \textbf{An insertion test.} A consumer image-editing tool placed a
  generic product cleanly in 30 of 50 edits, on one try each. The
  model's slot proposals are the narrow step: a person confirmed 51 of
  104.
\item
  \textbf{A protocol and a data release plan.} We give the label scheme,
  the usable-slot rule and its change log. We will release links, shot
  timestamps and labels. We will not release clips or frames.
\end{itemize}

Section 2 reviews related work. Section 3 describes the data and Section
4 the method. Section 5 gives results. Section 6 gives the insertion
test. Section 7 is the discussion, Section 8 the limits, and Section 9
ethics and data release.

\section{Related work}\label{related-work}

We found no published corpus-scale measure of placeable time, in
microdramas or in any other genre. Related work falls into five groups.
Our search used web search and abstract pages only. It did not cover
Google Scholar, ACM DL, IEEE Xplore or Chinese-language sources. A
manual pass on those is still to be done.

\subsection{Candidate-space datasets}\label{candidate-space-datasets}

The closest annotated resource is the CASE dataset {[}1{]}. It holds
manual binary maps of candidate spaces for advert implantation in street
images. It defines advert coverage as the share of image area that is a
candidate space. We reuse the idea of area share to define slot size.
CASE uses still outdoor images. It has no time axis, no camera motion
and no occlusion by people. A follow-up network is benchmarked on CASE
{[}2{]}. ADNet detects adverts that already exist in video frames
{[}3{]}. It finds existing ads. It does not find free places.

\subsection{Placement pipelines}\label{placement-pipelines}

Bhargavi et al.~describe a pipeline for 2D ad placement in linear TV
{[}4{]}. The pipeline finds empty space, handles occlusion and lighting,
and tracks the space through the shot. The setting is cooking shows. The
paper is a system description and gives no corpus statistics in the
abstract. Alam et al.~place products into images with segmentation and
diffusion inpainting, and filter the results by alignment {[}5{]}. They
work on images and report an average quality gain. They do not report
how many places exist or how long they last. A survey covers ad-break
timing in streaming media {[}6{]}. That topic is about when to interrupt
a video, and our topic is where inside a scene a product could appear. A
defensive publication describes finding regions with a vision-language
model and filling them by diffusion {[}7{]}. It gives a design and no
benchmark.

\subsection{Video insertion methods}\label{video-insertion-methods}

InsertAnywhere inserts an object into a video and introduces VOIBench
for evaluation {[}8{]}. Point2Insert guides insertion with points and
introduces PointBench, which scores controllability, background
preservation and temporal consistency {[}9{]}. VEFX-Bench collects human
ratings of video edits on instruction following, render quality and edit
exclusivity {[}10{]}. These works measure how well an insertion is made
on chosen clips. They do not measure how much room exists in a corpus.
We borrow their quality dimensions for the insertion test in Section 6.

\subsection{Microdrama datasets}\label{microdrama-datasets}

M-Drama is a bilingual benchmark for micro-drama understanding {[}11{]}.
It targets comprehension questions and has no surfaces, slots or
placement. DramaAD builds a dataset of short-drama episodes and edited
ad clips for ad-clip editing {[}12{]}. SkyScript-100M holds short-drama
scripts with camera labels {[}13{]}. Cao et al.~interviewed 28
micro-drama scriptwriters {[}14{]}. Hanney gives an essay on micro-drama
as a format and its integrated monetisation models {[}15{]}. None of
these measures room for a product in the footage.

\subsection{Industry claims}\label{industry-claims}

A Mirriad patent describes predicting the size and duration of insertion
zones in video {[}16{]}. Their zone attributes are close to our slot
attributes. Mirriad's chief executive has claimed ``6 to 12 additional
ad opportunities per hour of content'' {[}17{]}. It gives no method, and
the claim is the vendor's own. A count of ads and a count of placeable
seconds are different units, so we do not compare them directly. We note
that a number with a stated method did not exist for this genre.

\section{Data}\label{data}

\subsection{Corpus}\label{corpus}

The source is the official YouTube channels of 10 microdrama apps. We
found each channel from the app's own website or app listing, or by an
uploader name that matches the app. We rejected two apps because their
recent uploads did not fit the language filter. One had recent uploads
in Chinese. The other had only English dubs. We also rejected fan and
re-upload channels.

A video entered the candidate list if it met all of these filters:
official channel, 60 seconds or longer, not age-restricted, not
members-only, not marked as dubbed, and uploaded in 2025 or later. Most
are multi-episode compilations. Upload dates run from 2025-01-09 to
2026-11-12. The candidate list holds 190 videos.

We downloaded with yt-dlp, with no cookies and no sign-in, and with
paced requests. When YouTube asked for a bot check, the run stopped and
resumed later. We did not work around the check. The corpus closed at
105 videos. The audio is English. Some titles may be English dubs of
Chinese productions. ReelShort makes its own English-language
productions. We did not verify the origin of each title.

Table 1 gives the corpus.

\textbf{Table 1. Corpus by app.}

{\def\LTcaptype{none} 
\begin{longtable}[]{@{}lllll@{}}
\toprule\noalign{}
App & Videos & Minutes & Shots & Median shot (s) \\
\midrule\noalign{}
\endhead
\bottomrule\noalign{}
\endlastfoot
ReelShort & 20 & 454.6 & 13,947 & 1.63 \\
DramaBox & 10 & 144.6 & 4,005 & 1.80 \\
GoodShort & 10 & 173.9 & 4,885 & 1.80 \\
Kalos TV & 10 & 183.4 & 4,428 & 2.13 \\
FlexTV & 10 & 683.8 & 15,941 & 2.07 \\
MoboReels & 10 & 300.3 & 7,020 & 2.12 \\
My Drama & 9 & 88.4 & 2,424 & 1.80 \\
NetShort & 9 & 315.1 & 8,670 & 1.87 \\
Sereal+ & 10 & 159.9 & 4,118 & 1.87 \\
Vigloo & 7 & 68.5 & 1,839 & 1.97 \\
\textbf{Total} & \textbf{105} & \textbf{2,572.5 (42.9 h)} &
\textbf{67,277} & \textbf{1.88} \\
\end{longtable}
}

\subsection{Shot detection and
keyframes}\label{shot-detection-and-keyframes}

We detect shots with the AdaptiveDetector of PySceneDetect 0.7.3. It
scores frames at one quarter of the resolution. We replaced its default
cut rule with our own. A frame is a cut if any of three conditions
holds. The first is a ratio of at least 3 and a content score of at
least 30. The second is a ratio of at least 10 and a content score of at
least 20. The third is a ratio of at least 2 and a content score of at
least 50. The minimum shot length is 6 frames (0.2 s). We set these
values by eye on boundary sheets from 3 pilot videos.

The detector has known errors. It misses dissolves, cross-fades and
white flashes. This is the main error, and Kalos TV uses many such
transitions. Strobe effects can create short false shots. A split screen
counts as one shot. A shot that hides a dissolve may therefore hold two
scenes.

For each shot we extract 3 keyframes, at 10\%, 50\% and 90\% of its
length. The long side is 768 pixels. Processing takes about 5 seconds
per video minute on a laptop with no GPU.

\subsection{Overlay bands}\label{overlay-bands}

Each video has its own overlay bands. We find burned-in subtitles from
bright thin strokes in each horizontal band. We find static logos from
edges that appear in more than 50\% of samples. In the pilot, subtitles
sit at about 62\% to 78\% of frame height and appear in 48\% to 70\% of
samples. Moving watermarks and name cards are not detected.

\subsection{Pace}\label{pace}

Table 2 gives the pace of the corpus.

\textbf{Table 2. Pace of the corpus.}

{\def\LTcaptype{none} 
\begin{longtable}[]{@{}ll@{}}
\toprule\noalign{}
Measure & Value \\
\midrule\noalign{}
\endhead
\bottomrule\noalign{}
\endlastfoot
Cuts per minute & 26.2 \\
Mean shot (s) & 2.29 \\
Shot length quartiles (s) & 1.28 / 1.88 / 2.83 \\
Longest shot (s) & 55.0 \\
Shots of 1.0 s or longer & 87.6\% of shots, 96.1\% of runtime \\
Shots of 1.5 s or longer & 65.8\% of shots, 84.3\% of runtime \\
\end{longtable}
}

The usable-slot rule needs a shot of at least 1.5 seconds. About a third
of shots are shorter than that, but they hold only 15.7\% of the
runtime. Long shots carry most of the time.

\section{Method}\label{method}

Figure 1 gives an overview of the study.

\begin{figure}
\centering
\pandocbounded{\includegraphics[keepaspectratio,alt={The study in three parts: the census, the hand-labelled ground truth, and the insertion test.}]{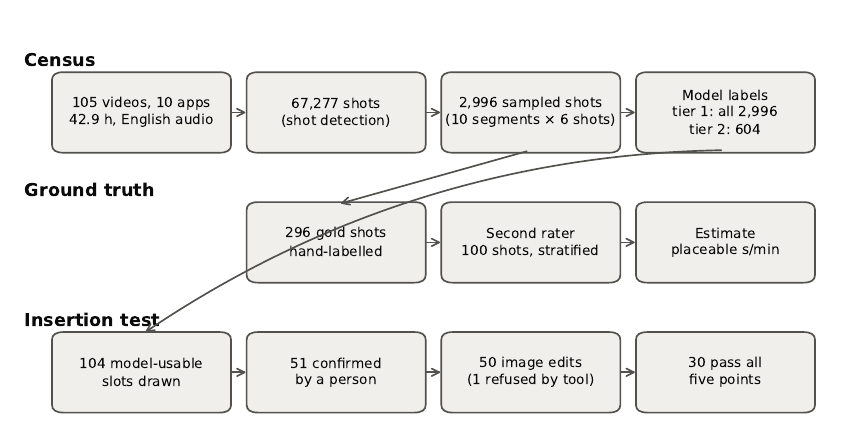}}
\caption{The study in three parts: the census, the hand-labelled ground
truth, and the insertion test.}
\end{figure}

\subsection{Sampling}\label{sampling}

From each video we cut 10 equal time segments. From each segment we draw
up to 6 shots of 1.0 s or longer, using a fixed seed. This gives up to
60 shots per video. Shorter shots are left out of the sample. They
cannot hold a usable slot, because the rule needs 1.5 s.

For the model census we take 300 shots per app, spread evenly over the
app's videos. ReelShort has 15 per video. Apps with 10 videos have 30
per video. My Drama has 33 or 34 per video, and Vigloo has 42 or 43. In
total 2,996 shots were labelled and 4 failed.

Shots are sampled with equal chance and not by length. The estimator
therefore works on lengths. Placeable seconds per minute is the total
length of sampled shots with a usable slot, divided by the total length
of sampled shots, times 60.

\subsection{Slots and slot types}\label{slots-and-slot-types}

A slot is one place in one shot where a hand-sized to tabletop-sized
product could sit or be held without changing the story. One shot can
hold several slots. We use five slot types.

\begin{itemize}
\tightlist
\item
  \textbf{surface-flat:} table, counter, desk, nightstand, vanity, bar
  top.
\item
  \textbf{shelf:} shelf, bookcase, open cabinet, windowsill.
\item
  \textbf{hand:} a hand holding, or able to hold, an object.
\item
  \textbf{floor-or-seat:} floor by a wall, sofa seat, bed, car seat.
\item
  \textbf{swap:} an unbranded object already in the scene that a product
  could replace.
\end{itemize}

For each shot we record setting, framing, number of people, overlay, a
not\_content flag, camera motion (static, slight or moving) and a flag
for whether the shot looks AI-generated. For each slot we record its
type, a box on the middle keyframe, a size class, whether it is visible
in all keyframes, occlusion, focus, lighting, story risk and which
product sizes fit. Size class comes from the box area as a share of the
frame. Small is under 1\%, medium is 1\% to 5\%, and large is over 5\%.

\subsection{The usable-slot rule}\label{the-usable-slot-rule}

A slot is usable when all of the following hold.

\begin{itemize}
\tightlist
\item
  The size is medium or large.
\item
  The slot is visible in all three keyframes.
\item
  Occlusion is none or partial.
\item
  Focus is sharp or soft.
\item
  Lighting is normal.
\item
  Story risk is low or medium.
\item
  The shot lasts at least 1.5 seconds.
\item
  The camera is not ``moving''.
\item
  The slot is not under the subtitle or logo band.
\end{itemize}

We report every number two ways. In ``band excluded'', a slot under the
band is unusable. In ``band ignored'', the band is not considered. We
report both because the YouTube uploads carry burned-in subtitles, and
the in-app versions may not, or may place them elsewhere. The
band-excluded version is our headline.

\subsection{Model labelling}\label{model-labelling}

The model sees one montage image of the 3 keyframes (start, middle,
end), and returns structured JSON. The prompt is the label scheme plus a
few rules. Most close-ups have zero slots. Faces, bodies and clothing
are never slots. Areas under subtitles or logos are not slots. The model
returns each box as \texttt{box\_2d} on a 0 to 1000 scale over the whole
montage, drawn on the middle panel. Code converts it to a percentage of
the middle frame. Size class comes from the box area and not from the
model's own guess.

We use two tiers.

\begin{itemize}
\tightlist
\item
  \textbf{Tier 1:} gemini-3.1-flash-lite with minimal thinking, on all
  2,996 sampled shots.
\item
  \textbf{Tier 2:} gemini-3.8-flash with low thinking, on 604 shots.
  These are a budget-limited random draw of 50.3\% of the tier-1 slot
  shots, plus a 5\% draw of tier-1 zero-slot shots as controls.
\end{itemize}

Tier 2 kept a slot on 58.4\% of the tier-1 slot shots it saw. On the 99
zero-slot controls it found slots on 3. The cost of all model labels was
\$3.43, made of \$2.05 for tier 1, \$1.35 for tier 2 and \$0.04 for the
gold top-up, in 3,659 calls.

\subsection{Pilot and protocol
changes}\label{pilot-and-protocol-changes}

A pilot on 5 videos (72 minutes) changed the scheme. The model's boxes
were on the wrong scale and often loose. We adopted the 0 to 1000 box
format, computed size class from the box, and made slots under overlays
unusable. We also repeated in the prompt that bodies and faces are never
slots and that zero slots is the common answer for close-ups. After the
full run started, the scheme was frozen. Section 4.6 describes the one
set of clarifications made after the first 100 hand labels.

\subsection{The gold set}\label{the-gold-set}

The gold set holds 300 shots, 30 per app, drawn at random with a seed.
We labelled 296 of them. Four were left blank (MoboReels 1, My Drama 2,
Sereal+ 1). The labeller is the author, working on an offline page that
shows the 3 keyframes and no model label. Boxes are drawn on the middle
frame. The protocol first planned a second hand-labeller and a second
model on a 10\% sample. Tier 2 took the place of the second model check,
and an outside person replaced the second hand-labeller (Section 5.5).

The first 100 shots were drawn from all sampled shots. Of these, 54 had
no tier-1 label, so we labelled them with tier 1 afterwards, using the
same model and prompt. The other 200 were drawn from shots that already
had a tier-1 label. The draw looks only at whether a label exists and
not at what it says.

After the first 100 shots, we found that two rules had been read in two
ways. First, empty wall, window or sky had been marked as slots. Second,
any shot with a series title or logo had been marked not\_content. We
wrote both rules out on the page (protocol version 2, 18 November) and
relabelled the 45 affected shots. A slot is now a place where a product
could rest or be held. Only a full title card, app promo screen, recap
text or black frame counts as not\_content.

The page pre-selects some answers to save time. For the shot, these are
not\_content no, camera static and AI-look unsure. For a slot, they are
occlusion none, focus sharp, lighting normal, story risk low, visible
yes and fit medium. Pre-selected answers pull ratings toward themselves.
The second rater gets the same defaults.

\subsection{Estimator and bootstrap}\label{estimator-and-bootstrap}

For a set of shots, the estimate is the total length of shots with a
usable slot, divided by the total length of the shots, times 60. We
compute the person's interval from 2,000 bootstrap draws, resampling
shots within each app, with a fixed seed. Each app has 300 census shots
and 30 gold shots, whatever its runtime. Pooled values therefore weight
the 10 apps equally, not by minutes of footage.

Because the sample holds only shots of 1.0 s or longer, we scale the
sample estimate to all footage with the runtime share of those shots
(96.1\%). Shorter shots cannot hold a usable slot.

\section{Results}\label{results}

\subsection{The model census: what a cheap model
reports}\label{the-model-census-what-a-cheap-model-reports}

Table 3 gives the tier-1 census on all 2,996 shots. We present it as
what a cheap model reports. Section 5.3 shows that it overstates the
room.

\textbf{Table 3. Tier-1 census (gemini-3.1-flash-lite), 2,996 shots.}

{\def\LTcaptype{none} 
\begin{longtable}[]{@{}
  >{\raggedright\arraybackslash}p{(\linewidth - 6\tabcolsep) * \real{0.2500}}
  >{\raggedright\arraybackslash}p{(\linewidth - 6\tabcolsep) * \real{0.2500}}
  >{\raggedright\arraybackslash}p{(\linewidth - 6\tabcolsep) * \real{0.2500}}
  >{\raggedright\arraybackslash}p{(\linewidth - 6\tabcolsep) * \real{0.2500}}@{}}
\toprule\noalign{}
\begin{minipage}[b]{\linewidth}\raggedright
App
\end{minipage} & \begin{minipage}[b]{\linewidth}\raggedright
Slot share (\%)
\end{minipage} & \begin{minipage}[b]{\linewidth}\raggedright
Placeable s/min, band excluded
\end{minipage} & \begin{minipage}[b]{\linewidth}\raggedright
Placeable s/min, band ignored
\end{minipage} \\
\midrule\noalign{}
\endhead
\bottomrule\noalign{}
\endlastfoot
DramaBox & 24.7 & 4.03 & 7.88 \\
FlexTV & 34.7 & 3.76 & 12.96 \\
GoodShort & 38.3 & 3.97 & 9.03 \\
Kalos TV & 40.3 & 5.35 & 13.70 \\
MoboReels & 26.7 & 2.48 & 8.25 \\
My Drama & 28.9 & 3.97 & 7.96 \\
NetShort & 34.8 & 5.34 & 12.78 \\
ReelShort & 34.4 & 7.12 & 12.45 \\
Sereal+ & 35.3 & 5.32 & 12.70 \\
Vigloo & 30.7 & 5.74 & 11.48 \\
\textbf{Pooled} & \textbf{32.9} & \textbf{4.64} & \textbf{10.93} \\
\end{longtable}
}

The model finds a slot in about a third of shots. It reports 4.64
placeable seconds per minute with the band excluded, and 10.93 with the
band ignored. The gap between the two columns is large. The band matters
a great deal to the model's count. Across apps the band-excluded value
runs from 2.48 to 7.12.

Tier 2 labelled 604 shots. Its slots on those shots are swap 154,
surface-flat 110, floor-or-seat 33 and hand 22. Tier 2 is stricter than
tier 1, since it keeps only 58.4\% of tier-1 slot shots, but Section 5.3
shows that it is not closer to the person.

\subsection{The hand-labelled
estimate}\label{the-hand-labelled-estimate}

Table 4 gives the main result. It compares the person and tier 1 on the
same 296 gold shots.

\textbf{Table 4. Person and tier 1 on the 296 gold shots.}

{\def\LTcaptype{none} 
\begin{longtable}[]{@{}lll@{}}
\toprule\noalign{}
& Person & Tier 1 \\
\midrule\noalign{}
\endhead
\bottomrule\noalign{}
\endlastfoot
Shots with any slot & 35 (11.8\%) & 96 (32.4\%) \\
Shots with a usable slot, band excluded & 9 (3.0\%) & 17 (5.7\%) \\
Shots with a usable slot, band ignored & 10 (3.4\%) & 47 (15.9\%) \\
Placeable s/min, band excluded & 2.0 (95\% interval 0.6 to 3.7) & 3.7 \\
Placeable s/min, band ignored & 2.2 (95\% interval 0.7 to 3.9) & 9.7 \\
\end{longtable}
}

\textbf{The headline is 2.0 placeable seconds per minute, with a 95\%
interval of 0.6 to 3.7, band excluded.} We state the limits of this
number next to it. It comes from the author's labels. It rests on 9
shots with a usable slot out of 296, so the interval is wide. An
independent second rater reaches the same value (Section 5.5).

The sample holds only shots of 1.0 s or longer, and these make up 96.1\%
of the runtime. Shorter shots cannot hold a usable slot. Over all
footage the value is therefore about 2.0 \(\times\) 0.961, or 1.9
seconds per minute.

Only 3.0\% of shots hold a usable slot by hand labels, with the band
excluded. A slot of any kind, usable or not, appears in 11.8\% of shots.

The tier-1 values on the gold shots (3.7 and 9.7) are close to its
values on the full census sample (4.6 and 10.9). The gold set is
therefore not an unusual draw for the model. With the band excluded, the
model's number is about twice the person's. With the band ignored, it is
more than four times.

Table 5 gives the person's values by app. We do not rank apps. With 30
shots per app, most apps have 0 to 2 usable shots.

\textbf{Table 5. Person's placeable seconds per minute by app, band
excluded (30 shots per app).}

{\def\LTcaptype{none} 
\begin{longtable}[]{@{}ll@{}}
\toprule\noalign{}
App & s/min \\
\midrule\noalign{}
\endhead
\bottomrule\noalign{}
\endlastfoot
ReelShort & 3.16 \\
DramaBox & 0 \\
GoodShort & 0 \\
Kalos TV & 7.47 \\
FlexTV & 0 \\
MoboReels & 1.77 \\
My Drama & 0 \\
NetShort & 3.78 \\
Sereal+ & 0 \\
Vigloo & 3.57 \\
\end{longtable}
}

\subsection{Where the person and the model
disagree}\label{where-the-person-and-the-model-disagree}

\textbf{Shot level.} On the question ``does this shot hold a slot'', the
person and tier 1 agree on 76\% of shots (kappa 0.34). Tier 1 finds 30
of the person's 35 slot shots, a recall of 0.86. Only 30 of its 96 slot
shots are confirmed, a precision of 0.31. The model therefore adds 66
slot shots that the person does not confirm, and misses 5.

For usable slots with the band excluded, the two raters share only 3
shots. The person has 9 usable shots, and the model has 17. The model's
usable shots are mostly different shots from the person's. Tier 2, on
its 46 gold shots, is no closer. It finds 7 of the person's 13 slot
shots and adds 14 that the person does not confirm (agreement 57\%,
kappa 0.10).

\textbf{Boxes.} Even when both say a shot has a slot, they rarely point
at the same place. Table 6 gives box matches.

\textbf{Table 6. Box matches between person and model.}

{\def\LTcaptype{none} 
\begin{longtable}[]{@{}
  >{\raggedright\arraybackslash}p{(\linewidth - 4\tabcolsep) * \real{0.3333}}
  >{\raggedright\arraybackslash}p{(\linewidth - 4\tabcolsep) * \real{0.3333}}
  >{\raggedright\arraybackslash}p{(\linewidth - 4\tabcolsep) * \real{0.3333}}@{}}
\toprule\noalign{}
\begin{minipage}[b]{\linewidth}\raggedright
Match rule
\end{minipage} & \begin{minipage}[b]{\linewidth}\raggedright
Person's slots matched (of 37)
\end{minipage} & \begin{minipage}[b]{\linewidth}\raggedright
Model's slots matched (of 103)
\end{minipage} \\
\midrule\noalign{}
\endhead
\bottomrule\noalign{}
\endlastfoot
Intersection over union at least 0.3 & 3 & 3 \\
Intersection over the smaller box at least 0.5 & 10 (27\%) & 10
(10\%) \\
\end{longtable}
}

The person draws a tight spot where a product would go. The model draws
a box around a whole surface. The second rule is more forgiving of this
difference, and agreement is still low.

\textbf{Slot types.} Table 7 gives the slot types on the gold shots.

\textbf{Table 7. Slot types on the gold shots.}

{\def\LTcaptype{none} 
\begin{longtable}[]{@{}
  >{\raggedright\arraybackslash}p{(\linewidth - 6\tabcolsep) * \real{0.2500}}
  >{\raggedright\arraybackslash}p{(\linewidth - 6\tabcolsep) * \real{0.2500}}
  >{\raggedright\arraybackslash}p{(\linewidth - 6\tabcolsep) * \real{0.2500}}
  >{\raggedright\arraybackslash}p{(\linewidth - 6\tabcolsep) * \real{0.2500}}@{}}
\toprule\noalign{}
\begin{minipage}[b]{\linewidth}\raggedright
Type
\end{minipage} & \begin{minipage}[b]{\linewidth}\raggedright
Person (37 slots)
\end{minipage} & \begin{minipage}[b]{\linewidth}\raggedright
Tier 1 (103 slots)
\end{minipage} & \begin{minipage}[b]{\linewidth}\raggedright
Tier 2 (23 slots, on 46 shots)
\end{minipage} \\
\midrule\noalign{}
\endhead
\bottomrule\noalign{}
\endlastfoot
swap & 14 & 13 & 10 \\
surface-flat & 14 & 32 & 9 \\
shelf & 9 & 3 & 0 \\
hand & 0 & 39 & 1 \\
floor-or-seat & 0 & 16 & 3 \\
\end{longtable}
}

The person used no hand slots and no floor-or-seat slots. Tier 1 used 39
hand slots and 16 floor-or-seat slots, which are 55 of its 103. These
two types are the main point of disagreement. The scheme allows both
types, but the author marked none on the gold shots. A hand moves and
belongs to an actor, and a seat is often covered by the person on it, so
both are harder to fill without changing the story. The model marks them
freely. The second rater marked 2 hands and 6 seats in 100 shots, so
another person draws the line close to where the author did (Section
5.5).

\textbf{Other fields.} Table 8 gives agreement on the remaining shot
fields.

\textbf{Table 8. Agreement between person and tier 1 on shot fields (296
shots).}

{\def\LTcaptype{none} 
\begin{longtable}[]{@{}lll@{}}
\toprule\noalign{}
Field & Agreement & Kappa \\
\midrule\noalign{}
\endhead
\bottomrule\noalign{}
\endlastfoot
not\_content & 99.3\% & 0.00 (almost no positives) \\
people & 80.1\% & 0.67 \\
camera & 82.8\% & 0.26 \\
framing & 64.9\% & 0.42 \\
setting & 47.0\% & 0.38 \\
looks\_ai\_generated & 4.4\% & 0.02 \\
\end{longtable}
}

The model agrees well on the number of people. It agrees poorly on
camera motion, framing and setting. The AI-look field is unusable, and
we dropped it. Camera agreement matters here, because the usable rule
excludes moving cameras.

\subsection{Why the correction failed}\label{why-the-correction-failed}

A natural idea is to correct the model census with the gold set. If we
know how often the model is wrong, we can adjust its count. We tried the
Rogan-Gladen correction {[}18{]}. It is (observed + specificity \(-\) 1)
\(\div\) (sensitivity + specificity \(-\) 1). We drew 2,000 bootstrap
samples.

Table 9 gives the error rates of tier 1 for ``shot has a usable slot''.

\textbf{Table 9. Tier-1 error rates against the person.}

{\def\LTcaptype{none} 
\begin{longtable}[]{@{}
  >{\raggedright\arraybackslash}p{(\linewidth - 10\tabcolsep) * \real{0.1667}}
  >{\raggedright\arraybackslash}p{(\linewidth - 10\tabcolsep) * \real{0.1667}}
  >{\raggedright\arraybackslash}p{(\linewidth - 10\tabcolsep) * \real{0.1667}}
  >{\raggedright\arraybackslash}p{(\linewidth - 10\tabcolsep) * \real{0.1667}}
  >{\raggedright\arraybackslash}p{(\linewidth - 10\tabcolsep) * \real{0.1667}}
  >{\raggedright\arraybackslash}p{(\linewidth - 10\tabcolsep) * \real{0.1667}}@{}}
\toprule\noalign{}
\begin{minipage}[b]{\linewidth}\raggedright
Rule
\end{minipage} & \begin{minipage}[b]{\linewidth}\raggedright
Positives
\end{minipage} & \begin{minipage}[b]{\linewidth}\raggedright
Sensitivity (shot count)
\end{minipage} & \begin{minipage}[b]{\linewidth}\raggedright
Specificity (shot count)
\end{minipage} & \begin{minipage}[b]{\linewidth}\raggedright
Sensitivity (by seconds)
\end{minipage} & \begin{minipage}[b]{\linewidth}\raggedright
Specificity (by seconds)
\end{minipage} \\
\midrule\noalign{}
\endhead
\bottomrule\noalign{}
\endlastfoot
Band excluded & 9 & 0.33 & 0.95 & 0.25 & 0.94 \\
Band ignored & 10 & 0.70 & 0.86 & 0.51 & 0.85 \\
\end{longtable}
}

No single app has 8 positives and 8 negatives, so every app uses the
pooled values.

The divisor of the correction is the sensitivity plus the specificity
minus 1. For placeable seconds we use the by-seconds values, so the
divisor is only 0.19 with the band excluded and 0.36 with it ignored. A
small change in 9 positives then moves the result a great deal. The
corrected pooled value is 6.8 placeable seconds per minute with the band
excluded, with a 95\% interval of 0 to 30.9. With the band ignored it is
5.6, with an interval of 0 to 23.8. Per-app corrected values run from 0
to 20 with intervals that reach 40 or more. Four app values were clipped
to 0.

The corrected value with the band excluded (6.8) is above the raw model
value (4.6), while the person says 2.0. The correction fails here for a
reason beyond the small sample. It assumes the model errs in the same
way on every shot. It does not. The model's extra slots are mostly hands
and seats. A correction that treats all of its errors alike cannot
account for this.

We therefore report the direct hand-label estimate as the headline. A
correction would need far more gold positives, and it would need errors
that do not depend on slot type.

\subsection{The second rater}\label{the-second-rater}

Figure 2 shows the estimates of the two people and the model.

\begin{figure}
\centering
\pandocbounded{\includegraphics[keepaspectratio,alt={Placeable seconds per minute on the 296 gold shots. Two people agree; the model reports about 2 times their value with the subtitle band excluded and more than 4 times with it ignored. The model has no interval because it was run once on every shot.}]{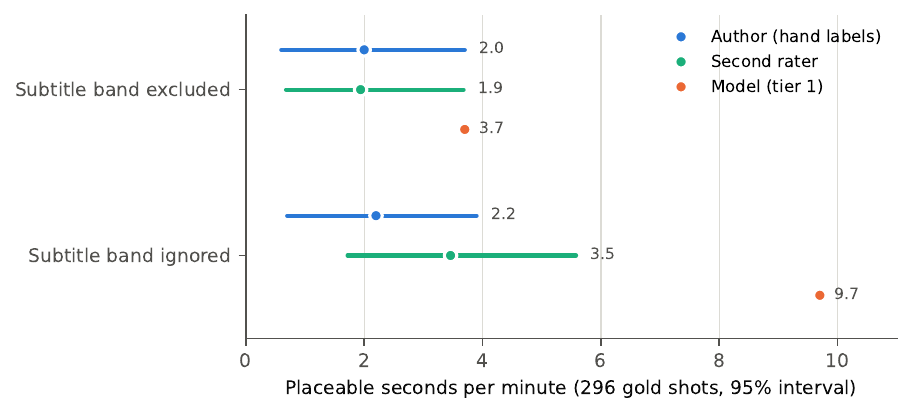}}
\caption{Placeable seconds per minute on the 296 gold shots. Two people
agree; the model reports about 2 times their value with the subtitle
band excluded and more than 4 times with it ignored. The model has no
interval because it was run once on every shot.}
\end{figure}

A second person labelled 100 of the gold shots without seeing any
labels. The person has no stake in the work and asked not to be named.
The sample has three strata.

\begin{itemize}
\tightlist
\item
  All 35 gold shots where the author found a slot.
\item
  30 of the 66 shots where only the model found a slot.
\item
  35 of the 195 shots where neither found a slot.
\end{itemize}

The shots were shuffled with a fixed seed. The page, rules and
pre-selected answers were the same as the author's (22 November). The
sample is enriched for slots on purpose. To estimate values for all 296
gold shots, we weight each stratum by its size in the gold set (35/35,
66/30 and 195/35). Intervals come from 2,000 bootstrap draws within
strata. Table 10 gives the result by stratum, and Table 11 gives
agreement.

\textbf{Table 10. Second rater by stratum.}

{\def\LTcaptype{none} 
\begin{longtable}[]{@{}
  >{\raggedright\arraybackslash}p{(\linewidth - 6\tabcolsep) * \real{0.2500}}
  >{\raggedright\arraybackslash}p{(\linewidth - 6\tabcolsep) * \real{0.2500}}
  >{\raggedright\arraybackslash}p{(\linewidth - 6\tabcolsep) * \real{0.2500}}
  >{\raggedright\arraybackslash}p{(\linewidth - 6\tabcolsep) * \real{0.2500}}@{}}
\toprule\noalign{}
\begin{minipage}[b]{\linewidth}\raggedright
Stratum
\end{minipage} & \begin{minipage}[b]{\linewidth}\raggedright
Shots
\end{minipage} & \begin{minipage}[b]{\linewidth}\raggedright
Second rater: any slot
\end{minipage} & \begin{minipage}[b]{\linewidth}\raggedright
Usable, band excluded: author / second rater / both
\end{minipage} \\
\midrule\noalign{}
\endhead
\bottomrule\noalign{}
\endlastfoot
Author found a slot & 35 & 30 & 9 / 8 / 6 \\
Only the model found a slot & 30 & 13 & 0 / 0 / 0 \\
Neither found a slot & 35 & 1 & 0 / 0 / 0 \\
\end{longtable}
}

\textbf{Table 11. Agreement, weighted to all 296 gold shots.}

{\def\LTcaptype{none} 
\begin{longtable}[]{@{}
  >{\raggedright\arraybackslash}p{(\linewidth - 4\tabcolsep) * \real{0.3333}}
  >{\raggedright\arraybackslash}p{(\linewidth - 4\tabcolsep) * \real{0.3333}}
  >{\raggedright\arraybackslash}p{(\linewidth - 4\tabcolsep) * \real{0.3333}}@{}}
\toprule\noalign{}
\begin{minipage}[b]{\linewidth}\raggedright
Pair
\end{minipage} & \begin{minipage}[b]{\linewidth}\raggedright
``Shot has a slot'': agreement, kappa
\end{minipage} & \begin{minipage}[b]{\linewidth}\raggedright
``Shot has a usable slot'', band excluded: agreement, kappa
\end{minipage} \\
\midrule\noalign{}
\endhead
\bottomrule\noalign{}
\endlastfoot
Author vs second rater & 86.8\%, 0.53 & 98.3\%, 0.70 \\
Second rater vs tier 1 & 83.5\%, 0.59 & not computed \\
Author vs tier 1 & 76.0\%, 0.34 & see Section 5.3 \\
\end{longtable}
}

\textbf{The two people agree well on usable slots} (kappa 0.70). They
agree less on whether a shot has any slot. The second rater marks a slot
in 21.7\% of shots (95\% interval 16.5 to 27.3), against 11.8\% for the
author. The usable rule then removes most of the difference.

\textbf{The headline holds.} Weighted to all 296 gold shots, the second
rater gives 1.9 placeable seconds per minute with the band excluded
(95\% interval 0.7 to 3.7). The author's labels on the same 100 shots,
weighted the same way, give 1.9 (0.7 to 3.5). With the band ignored, the
second rater gives 3.5 (1.7 to 5.6) and the author 2.1. Tier 1 gives 3.7
and 9.7 on the gold shots.

\textbf{The model's extra slots are partly real but rarely usable.} On
the 30 shots where only the model found a slot, the second rater found a
slot on 13. None of these 13 is usable with the band excluded, and 3 are
usable with the band ignored.

\textbf{People point at the same place; the model does not.} Of the
author's 37 slots, 17 (46\%) match a second-rater box at intersection
over union 0.3 or more. The match with tier 1 was 3 of 37. On matched
boxes, the two people agree on slot type 82\% of the time (14 of 17).

\textbf{Hands and seats.} The second rater marked 47 slots: surface-flat
27, swap 12, floor-or-seat 6, hand 2 and shelf 0. So a second person
also marks few hands, and some seats. Places the author called shelves,
the second rater mostly called surfaces. Tier 1 marked 39 hands on the
same 296 shots.

Because the sample is enriched, the unweighted agreement on the 100
shots is not the agreement on a random shot. The weighted values in
Table 11 are the ones to read. The pre-selected answers apply to both
people, so their agreement may be a little higher than it would be
without defaults.

\section{Insertion test}\label{insertion-test}

This section gives the method, a six-slot pilot and the full test on 51
slots.

\subsection{Method}\label{method-1}

For each slot we insert a generic, unbranded test product on the middle
keyframe with an image edit. The products carry no real brand, so no
real brand is implied. The tool is Google Flow on the free credits of a
consumer plan, in November 2026: Nano Banana 2.1 for image edits and Veo
3.1 Lite for clips. Clips were made only in the pilot.

We score each result on five points. A pass needs all five.

\begin{enumerate}
\def\labelenumi{\arabic{enumi}.}
\tightlist
\item
  The product is present.
\item
  The product's shape is kept.
\item
  The scene outside the slot is unchanged.
\item
  Contact, shadow and scale look plausible.
\item
  The product sits in the marked slot.
\end{enumerate}

These points follow the dimensions used by VOIBench, PointBench and
VEFX-Bench {[}8, 9, 10{]}. Those benchmarks also score temporal
stability, which needs video. We measured it only for the pilot clips
(Section 6.2).

The census measures room. The insertion test asks whether a generative
tool can fill that room. We planned about 60 usable slots, balanced over
slot type and size class. The gold set holds only 9 usable slots, so we
draw from the model's usable slots across the whole census and keep only
those a person confirms. Outside the gold set, the model marked 162
shots as having a usable slot. We drew 104 of them, with one slot per
shot and at most three shots per video, stratified by slot type and
size. The author then confirmed or rejected each box on the middle
keyframe. 51 of the 104 were confirmed (49\%). Confirmation ran from
33\% to 65\% across the two most common types: surface-flat large 10 of
30, surface-flat medium 17 of 29, swap large 5 of 10 and swap medium 11
of 17. So about half of what the model calls usable, a person also calls
usable. This agrees with the census, where the model's placeable seconds
per minute were about twice the hand-labelled value. We used all 51
confirmed slots, not 60.

Each slot gets one of three generic, unbranded products, made in Flow: a
frosted-glass bottle, a plain smartphone and a plain canvas tote bag.
The product matches what the slot holds. A slot that is a phone gets the
phone. A bag, briefcase or backpack, or a large floor slot, gets the
tote bag. Every other slot gets the bottle: 40 slots get the bottle, 6
the bag and 5 the phone. Each prompt is built from the model's own
description of the slot and has three parts. It says where the slot is,
using the description and the box position. It caps the height by fit
size (6\%, 10\% or 18\% of the frame height for a small, medium or large
fit), or for a swap, keeps the size of the object being replaced. It
says to match the focus of the area around the slot. The script is
\texttt{insertion/full\_prompts.py}.

\subsection{Pilot}\label{pilot}

We ran the pilot on the six gold shots where both people marked a usable
slot. Three are surface-flat slots and three are swaps. The product was
one generic frosted-glass bottle with a black cap. The image edit was
Nano Banana 2.1 in Flow's per-image edit view, with the bottle as a
reference image and one output per slot. The clips were Veo 3.1 Lite: 8
s, 720p, with the edited frame as the start frame. All of this used the
free credits of a consumer plan.

\textbf{Image edits.} On the first attempt, three of six edits were
clean. The other three failed in two ways. In one, the product was
placed off the slot. In two, it was too large and too sharp for a soft
background or foreground. We changed the prompt, not the number of
tries. Each prompt named the object or surface by what it is and where
it is in the frame. It capped the product's height as a share of the
frame and compared it with a nearby object. It told the model to match
the focus of the area around the slot. With this prompt, all three
failed slots were clean on a single output.

Table 12 gives the pixel change. The edit is resized back to the input
size. ``Outside'' is everything outside the slot box padded by 8\% of
the frame, leaving out the tool's watermark corner.

\textbf{Table 12. Pixel change in the pilot image edits (grey levels,
0--255).}

{\def\LTcaptype{none} 
\begin{longtable}[]{@{}
  >{\raggedright\arraybackslash}p{(\linewidth - 10\tabcolsep) * \real{0.1667}}
  >{\raggedright\arraybackslash}p{(\linewidth - 10\tabcolsep) * \real{0.1667}}
  >{\raggedright\arraybackslash}p{(\linewidth - 10\tabcolsep) * \real{0.1667}}
  >{\raggedright\arraybackslash}p{(\linewidth - 10\tabcolsep) * \real{0.1667}}
  >{\raggedright\arraybackslash}p{(\linewidth - 10\tabcolsep) * \real{0.1667}}
  >{\raggedright\arraybackslash}p{(\linewidth - 10\tabcolsep) * \real{0.1667}}@{}}
\toprule\noalign{}
\begin{minipage}[b]{\linewidth}\raggedright
Slot
\end{minipage} & \begin{minipage}[b]{\linewidth}\raggedright
Type
\end{minipage} & \begin{minipage}[b]{\linewidth}\raggedright
Attempt
\end{minipage} & \begin{minipage}[b]{\linewidth}\raggedright
Mean change outside
\end{minipage} & \begin{minipage}[b]{\linewidth}\raggedright
Outside pixels changed \textgreater25
\end{minipage} & \begin{minipage}[b]{\linewidth}\raggedright
Mean change inside box
\end{minipage} \\
\midrule\noalign{}
\endhead
\bottomrule\noalign{}
\endlastfoot
P01 & surface-flat & 1 & 2.9 & 0.6\% & 45.8 \\
P02 & swap & 1 & 4.2 & 1.2\% & 51.2 \\
P03 & swap & 1 & 6.2 & 5.0\% & 3.1 \\
P04 & surface-flat & 1 & 2.1 & 0.2\% & 43.3 \\
P05 & swap & 1 & 1.8 & 0.3\% & 36.8 \\
P06 & surface-flat & 1 & 4.9 & 3.3\% & 84.9 \\
P03 & swap & 2 & 3.0 & 0.5\% & 31.7 \\
P05 & swap & 2 & 1.9 & 0.2\% & 45.2 \\
P06 & surface-flat & 2 & 1.8 & 0.1\% & 36.5 \\
\end{longtable}
}

The failed placement shows up in the numbers. P03's first attempt
changed almost nothing inside the box (3.1) and more outside it (5.0\%
of pixels). Swapping out a light source has a side effect: when the
bottle replaced the lamp in P05, the lamp's glow went too.

\textbf{Clips.} We made clips from the three slots that were clean on
the first attempt. We tracked the bottle every 0.25 s by template
matching. In P01 and P04 it moved at most 16 and 18 pixels at 720 px
wide, and the lowest match score was 0.95 and 0.98. In P02 the actor
walks in front of the bottle at about 3.5 s. The bottle stays behind him
in the right depth order and goes soft as the focus moves to him.

The clips failed in other ways. The video model redrew the burned-in
subtitles: it doubled a line, added a line of Chinese text, and dropped
every subtitle within 2--4 s. It also produced a new performance, so the
actors do not move as in the source. The clip step therefore shows that
a product inserted into a still frame survives a generated shot. It does
not show insertion into the original footage. That needs a
video-to-video edit that keeps the original shot, which we did not test.
One pilot source video had been removed from YouTube by the time we
tried.

Six slots are too few to estimate a pass rate. The pilot shows only that
the image step works when the prompt names the place, size and focus,
and that the clip step is not yet a faithful edit of real footage.

\subsection{Full test}\label{full-test}

The tool refused one of the 51 frames at upload. Its message cited its
policy on content related to minors, and we did not work around it. That
leaves 50 edits. Outside the slot, the edits changed little. The median
share of pixels that changed by more than 25 grey levels was 0.35\% or
less for surface, swap, hand and shelf slots, and 1.8\% for floor slots.
One floor slot changed 12\%, and every other edit changed at most 1.9\%.

The author scored each of the 50 edits on the five image points, and 30
passed all five: 60\% (95\% Wilson interval 46--72\%). Only one person
scored the edits, and that person also wrote the prompts. A second,
blind scorer is left for future work. Table 13 gives the result for each
point. The product was present, kept its shape and sat in the marked
slot in 47 of 50 edits. The weak point was contact, shadow and scale,
which passed in 35. Most notes on failed edits are about scale. About
seven say the product was too small, for example ``very small size'' and
``bottle is too short''. Three say it was too large, and three more say
only that the scale was wrong. The fixed height caps (6\%, 10\%, 18\% of
the frame) seem to have pushed the bottle too small more often than too
large. A cap based on an object in the scene, such as ``the height of
the glass beside it'', worked in the pilot and is the obvious next step.

\textbf{Table 13. Full insertion test, author's scores (n = 50).}

{\def\LTcaptype{none} 
\begin{longtable}[]{@{}lll@{}}
\toprule\noalign{}
Point & Passed & Rate (95\% interval) \\
\midrule\noalign{}
\endhead
\bottomrule\noalign{}
\endlastfoot
Product present & 47 & 94\% (84--98) \\
Shape kept & 47 & 94\% (84--98) \\
Scene outside the slot unchanged & 43 & 86\% (74--93) \\
Contact, shadow and scale plausible & 35 & 70\% (56--81) \\
In the marked slot & 47 & 94\% (84--98) \\
\textbf{All five} & \textbf{30} & \textbf{60\% (46--72)} \\
\end{longtable}
}

\textbf{Table 14. Pass rate (all five points) by slot type, size class
and product.}

{\def\LTcaptype{none} 
\begin{longtable}[]{@{}lll@{}}
\toprule\noalign{}
Group & Passed / n & Rate (95\% interval) \\
\midrule\noalign{}
\endhead
\bottomrule\noalign{}
\endlastfoot
Surface-flat & 14 / 27 & 52\% (34--69) \\
Swap & 10 / 15 & 67\% (42--85) \\
Hand & 3 / 3 & 100\% (44--100) \\
Floor or seat & 2 / 3 & 67\% (21--94) \\
Shelf & 1 / 2 & 50\% (9--91) \\
Large slot & 13 / 21 & 62\% (41--79) \\
Medium slot & 17 / 29 & 59\% (41--74) \\
Bottle & 21 / 40 & 52\% (37--67) \\
Tote bag & 5 / 6 & 83\% (44--97) \\
Phone & 4 / 4 & 100\% (51--100) \\
\end{longtable}
}

Table 14 gives the pass rate by slot type, size class and product. The
groups are small and their intervals overlap. The one pattern worth a
follow-up is that like-for-like swaps did better than placing a new
object on a surface: a phone for a phone, or a bag for a bag. A swap
inherits the scale and the contact of the object it replaces. A new
object on a surface has to get both right on its own. We do not report
results by camera motion, because camera motion is judged from three
frames and agreement on it is low (kappa 0.26). Figure 3 gives the share
of edits that pass each point. Figure 4 shows the chain from
model-proposed slots to clean edits.

\begin{figure}
\centering
\pandocbounded{\includegraphics[keepaspectratio,alt={Share of the 50 edits passing each point, with 95\% Wilson intervals.}]{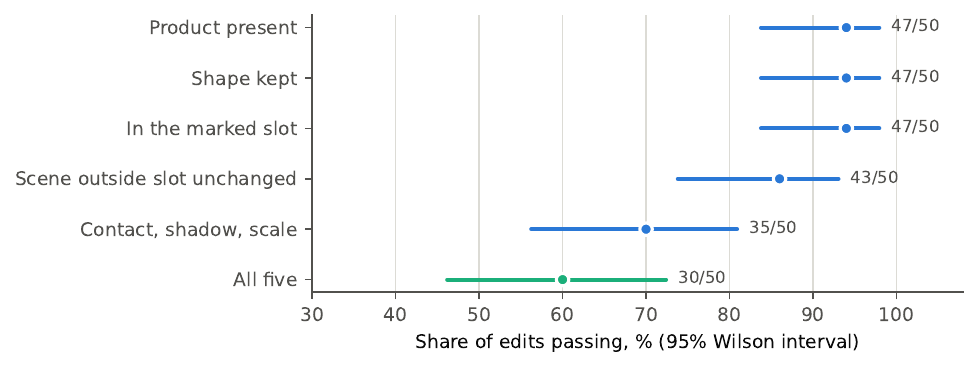}}
\caption{Share of the 50 edits passing each point, with 95\% Wilson
intervals.}
\end{figure}

\begin{figure}
\centering
\pandocbounded{\includegraphics[keepaspectratio,alt={From model-proposed slots to clean edits.}]{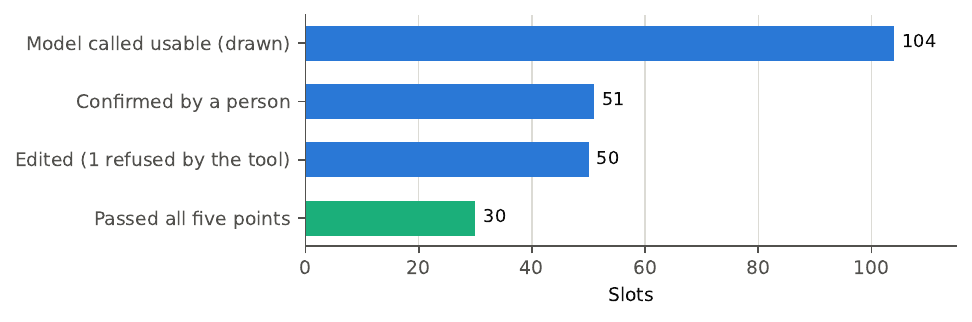}}
\caption{From model-proposed slots to clean edits.}
\end{figure}

Put together, the chain is narrow. Of 104 slots the model called usable,
a person confirmed 51. The tool refused 1 and produced a passing edit,
on a single try, for 30. So about 29\% of the model's usable slots (95\%
interval 21--38\%) became a clean still with a product in it, without
any human retouching. All of this was done on a consumer plan's free
credits.

\section{Discussion}\label{discussion}

\subsection{What 2 seconds per minute
means}\label{what-2-seconds-per-minute-means}

The estimate over all footage is about 1.9 placeable seconds per minute.
Table 15 turns it into amounts of footage. All values are simple
arithmetic on the numbers above.

\textbf{Table 15. What the estimate means for footage of different
lengths.}

{\def\LTcaptype{none} 
\begin{longtable}[]{@{}
  >{\raggedright\arraybackslash}p{(\linewidth - 4\tabcolsep) * \real{0.3333}}
  >{\raggedright\arraybackslash}p{(\linewidth - 4\tabcolsep) * \real{0.3333}}
  >{\raggedright\arraybackslash}p{(\linewidth - 4\tabcolsep) * \real{0.3333}}@{}}
\toprule\noalign{}
\begin{minipage}[b]{\linewidth}\raggedright
Footage
\end{minipage} & \begin{minipage}[b]{\linewidth}\raggedright
Placeable seconds at 1.9 s/min
\end{minipage} & \begin{minipage}[b]{\linewidth}\raggedright
Range from the 0.6 to 3.7 interval, before the 0.961 scaling
\end{minipage} \\
\midrule\noalign{}
\endhead
\bottomrule\noalign{}
\endlastfoot
One 1-minute episode & 1.9 & 0.6 to 3.7 \\
One 10-minute compilation & 19 & 6 to 37 \\
One hour & 114 & 36 to 222 \\
The whole corpus (2,572.5 minutes) & about 4,900 (about 81 minutes) &
not computed \\
\end{longtable}
}

The same arithmetic on the model's census value (4.64) gives 46.4
seconds per 10-minute compilation, which is more than twice the person's
value.

Two points limit how to read the table. First, placeable seconds are
spread over shots of 1.5 seconds or longer. The census does not say how
long the usable runs are, or whether a usable slot continues across a
cut. A placement that needs one unbroken run would find fewer
opportunities than the total suggests. We did not measure run lengths.
Second, only 3.0\% of sampled shots hold a usable slot. In a 1-minute
episode, the room is a few seconds, in a few places.

For a business that wants many placements per episode, the room is
small. For a business that wants one or two placements in a long
compilation, 19 seconds per 10 minutes may be enough, if the slots can
be filled well and fall where the buyer wants them. The census does not
test either claim.

\subsection{Hands and seats}\label{hands-and-seats}

The main point of disagreement between person and model is hands and
seats. The model marks hands and seats often. The person does not mark
them at all. Hands and seats make up 55 of the model's 103 slots on the
gold shots. It also shows why the correction fails, because the model's
error depends on slot type.

The choice is a matter of judgement, but it is stable across two people.
A buyer who accepts a product held in a hand would count more room than
we do. We report the rule we used. Readers who use a different rule
should relabel.

\subsection{Model labels are not ground truth for this
task}\label{model-labels-are-not-ground-truth-for-this-task}

The model finds most of what the person finds. Its recall is 0.86. It
adds many slots that the person does not confirm, and its boxes seldom
point at the same place. A second model did not close the gap. We
conclude that model labels are not ground truth for this task. They are
useful to find candidates. They are not a substitute for a person when
the aim is a count.

This has a practical side. A pipeline that uses a cheap model to decide
where to place a product will propose many slots that a person would
reject. It needs a checking step.

\subsection{Finding the room is harder than filling
it}\label{finding-the-room-is-harder-than-filling-it}

The insertion test puts the two steps side by side. A person confirmed
about half of the slots the model proposed (51 of 104). On the confirmed
slots, a consumer image tool made a clean edit 60\% of the time, on a
single try, and it nearly always put the product in the right place (47
of 50). Its failures were mostly about scale, which a better prompt or a
second try may fix. The step with the larger loss is finding the slot,
not filling it. That is the step this paper measures.

The test is still narrow. It covers still frames, one scorer and generic
products. Putting a product into the original moving footage without
changing the performance is a different problem, and we did not solve it
here.

\section{Limits}\label{limits}

We state each limit plainly.

\begin{itemize}
\tightlist
\item
  \textbf{Labellers.} The author labelled all 296 gold shots. A second
  person labelled 100 of them, in an enriched sample. Two people are
  still a small panel.
\item
  \textbf{Few positives.} The headline rests on 9 shots with a usable
  slot. The intervals are wide. We do not rank apps. Per-app values are
  from 30 shots each.
\item
  \textbf{Pre-selected answers.} The labelling page pre-selects some
  answers. They may pull ratings toward the defaults. The second rater
  has the same defaults, so the second rater will not remove this
  effect.
\item
  \textbf{Rule choices.} The usable rule and its size thresholds are our
  choice. Rules were clarified after the first 100 labels, and 45 shots
  were relabelled. The hand and seat decision changes the result.
\item
  \textbf{Source of footage.} The videos are uploads by the apps to
  YouTube. They are not the in-app episodes. They may be re-cut and may
  carry extra subtitles.
\item
  \textbf{Scope.} The corpus holds English-audio titles from 10 apps,
  uploaded in 2025 and 2026. Some may be dubs. Origin was not verified
  per title.
\item
  \textbf{Keyframes.} Three frames per shot can miss motion and
  occlusion between them. Camera motion is judged from three frames, and
  agreement on it is low (kappa 0.26).
\item
  \textbf{Shot detection.} The detector misses dissolves, and some
  ``shots'' hold two.
\item
  \textbf{Overlay bands.} Moving watermarks and name cards are not
  detected.
\item
  \textbf{Models.} The models used are those available in November 2026.
  Results may change with newer models.
\item
  \textbf{Related work search.} The search covered web search and
  abstract pages. Some entries were not opened in full.
\item
  \textbf{Insertion test.} One person scored the edits, and that person
  also wrote the prompts. The test covers still frames only. The clips
  in the pilot are generated shots, not edits of the original footage.
  The tool refused one frame under its policy on content related to
  minors.
\end{itemize}

\section{Ethics and data release}\label{ethics-and-data-release}

We share no video clips and no frames. The release will hold video
links, shot timestamps and labels. Anyone who wants the footage can
fetch it from the public links.

We downloaded only public videos from the official channels of the apps.
We used no cookies and no sign-in. We paced our requests. When YouTube
asked for a bot check, we stopped and resumed later. We bypassed no
checks.

The test products in Section 6 are generic and unbranded, so the work
implies no real brand. The paper is about measurement and insertion. We
release the shot table, the slot labels from both people and the model,
the video IDs, the shot times and the code. Labels and tables are under
CC BY 4.0 and code under the MIT licence. We do not release frames or
video, because the footage belongs to the apps. Some source videos have
since been removed from YouTube, so some IDs may no longer resolve.

\section*{Acknowledgements}\label{acknowledgements}
\addcontentsline{toc}{section}{Acknowledgements}

We thank the second rater, who asked not to be named.

\section*{AI-assistance disclosure}\label{ai-assistance-disclosure}
\addcontentsline{toc}{section}{AI-assistance disclosure}

The pipeline code, analysis and draft text were produced with an AI
coding assistant (Claude) under the author's direction. The author
labelled the gold set and checked the results. Vision-model labels are
from Google Gemini models, as listed in Section 4.4.

\section*{References}\label{references}
\addcontentsline{toc}{section}{References}

\begin{enumerate}
\def\labelenumi{\arabic{enumi}.}
\tightlist
\item
  Dev, S., Hossari, M., Nicholson, M., McCabe, K., et al.~The CASE
  Dataset of Candidate Spaces for Advert Implantation. Proc. MVA 2019.
  arXiv:1903.08943.
\item
  Dev, S., Javidnia, H., Hossari, M., Nicholson, M., et al.~Identifying
  Candidate Spaces for Advert Implantation. Proc. IEEE 7th Int. Conf. on
  Computer Science and Network Technology (CSNT) 2019. arXiv:1910.03227.
\item
  Hossari, M., Dev, S., Nicholson, M., McCabe, K., et al.~ADNet: A Deep
  Network for Detecting Adverts. Proc. 26th Irish Conf. on Artificial
  Intelligence and Cognitive Science (AICS) 2018. arXiv:1811.04115.
\item
  Bhargavi, D., Sindwani, K., Gholami, S. Framework for 2D Ad Placements
  in LinearTV. arXiv preprint, 2022. arXiv:2212.02450.
\item
  Alam, M. M., Sokhandan, N., Goodman, E. Automated Virtual Product
  Placement and Assessment in Images using Diffusion Models. CVPR
  Workshops (AI4CC) 2024. arXiv:2405.01130.
\item
  De Silva, W., Fernando, A. Toward intelligent ad breaks: a survey and
  taxonomy of AI-driven ad placement in streaming media. IEEE Access
  13:163844--163868, 2025.
\item
  Kakumani, L. V. Automated Context-Aware In-Video Advertising Through
  Multimodal Generative Models. Technical Disclosure Commons, Defensive
  Publications Series no. 10792, 2026.
  \url{https://www.tdcommons.org/dpubs_series/10792}
\item
  Jin, H., Jang, H., Hyung, J., Kim, J., et al.~InsertAnywhere:
  Geometrically Grounded and Optics-Aware Video Object Insertion. arXiv
  preprint, 2025. arXiv:2512.17504.
\item
  Zhou, Y., Yang, X., Zi, B., Zhang, L., et al.~Point2Insert: Video
  Object Insertion via Sparse Point Guidance. arXiv preprint, 2026.
  arXiv:2602.04167.
\item
  Gao, X., Jiang, S., Liu, B., Chen, X., et al.~VEFX-Bench: A Holistic
  Benchmark for Generic Video Editing and Visual Effects. arXiv
  preprint, 2026. arXiv:2604.16272.
\item
  Qin, Y., Chen, S.-Z., Yu, Z., Cheng, S., et al.~Beyond Sparse Rewards:
  A New Benchmark and Structure-Aware Graph Alignment for Micro-Drama
  Understanding. EMNLP 2026. arXiv:2609.07107.
\item
  Wang, X., Li, X., Wei, Y., Song, X., et al.~From Long Videos to
  Engaging Clips: A Human-Inspired Video Editing Framework with
  Multimodal Narrative Understanding. EMNLP 2025 Industry Track.
  arXiv:2507.02790.
\item
  Tang, J., Jia, Q., Xie, Y., Gong, Z., et al.~SkyScript-100M:
  1,000,000,000 Pairs of Scripts and Shooting Scripts for Short Drama.
  arXiv preprint, 2024. arXiv:2408.09333.
\item
  Cao, G., He, T., Liu, Y., Ray LC. Audience in the Loop: Viewer
  Feedback-Driven Content Creation in Micro-drama Production on Social
  Media. CHI 2026. arXiv:2602.14045.
\item
  Hanney, R. Micro-Drama: From Chinese Phenomenon to Global Trend.
  Zenodo, 2025. \url{doi:10.5281/zenodo.18043168}.
\item
  Harris, T., McLauchlan, P., Ok, D. (Mirriad Advertising PLC).
  Predicting future insertion zone metadata. US Patent 10,592,752 B2,
  2020.
\item
  Madison and Wall. An Interview With Mirriad's Stephan Beringer. 11
  March 2024.
  \url{https://madisonandwall.substack.com/p/an-interview-with-mirriads-stephan}
  (vendor claim).
\item
  Rogan, W. J., Gladen, B. Estimating prevalence from the results of a
  screening test. American Journal of Epidemiology 107(1):71--76, 1978.
\end{enumerate}

\end{document}